\documentclass[11pt]{article}
\usepackage[hmargin=0.94in,vmargin=0.88in]{geometry}
\usepackage{amsmath,amssymb,amsthm,booktabs,graphicx,microtype}
\usepackage[hidelinks]{hyperref}
\newtheorem{proposition}{Proposition}

\newcommand{\E}{\mathbb E}
\newcommand{\Pcal}{\mathcal P}
\renewcommand{\topfraction}{0.90}
\renewcommand{\textfraction}{0.08}
\renewcommand{\floatpagefraction}{0.78}
\newcommand{\NLayouts}{11}
\newcommand{\NTrials}{792}
\newcommand{\SavingsLower}{0.01576}
\newcommand{\SavingsUpper}{0.05277}
\newcommand{\MeanActive}{2.78669}
\newcommand{\MeanFixed}{2.83172}
\newcommand{\AUCActive}{0.800385}
\newcommand{\AUCFixed}{0.800399}
\newcommand{\ObservedSaving}{0.04503}
\newcommand{\CalculatorActive}{2.19390}
\newcommand{\CalculatorFixed}{2.20892}

\newcommand{\CalculatorRobustLower}{0.00908}
\newcommand{\CalculatorRobustUpper}{0.02229}
\newcommand{\SmallStatePaths}{83,864}

\begin{document}
\title{When query order changes the cost of ranking from rounded summaries}
\author{Peida Li}
\date{December 6, 2026}
\maketitle

\begin{abstract}
Changing query order can reduce ranking cost under rounded calibration. Adaptive and preordered policies with logical skips agree on up to five query response profiles. With six profiles and one reserved position per mask, adaptivity saves 0.245 verifications at AUC 0.80 against discretionary skipping. A strict gap also occurs below that ceiling. The original ICAR16 analysis was inconclusive. A supplementary prediction locked after calibration and before evaluation bounded the robust saving below 0.05 questions. Reoptimization on 416 held-out examinees gave equal costs. Frozen mixtures also agreed, using 1.36054 questions and attaining AUC 0.73617 against a target of 0.73691. Discretionary skips matched the adaptive optimum at the reference prior in 11 stimulus codebooks. In Census, eight-label certification increased from 124 to 128 of 128 learning blocks with the same scoring rule and AUC 0.76792.
\end{abstract}

Historical calibration can help when labels on a new task are expensive. A data custodian may share rounded moments or class frequencies while the downstream learner sees a small labeled sample. The release then defines several compatible calibrations. Paying for another label is useful only when its answer affects a decision that matters for the ranking. This motivates two questions. Which aspects of the ranking does a rounded release already determine? When does the ability to change the order of queries reduce the number of additional verifications?

A fixed feature score illustrates the first question. A large dictionary may contain weak or redundant interactions, and class-conditional moments can identify relative directions even when the signs of individual contrasts remain unknown. Our earlier analysis used signed graphs on rounded covariance summaries and assessed orientation of prespecified terms \cite{prior}. Here we select and weight the score from the rounded release itself. We then propagate integer marginal states shared across intersecting count constraints. This makes it possible to test what the release certifies at a fixed label budget without changing the score, the queried labels or the graph width.

The second question concerns what to verify next. Bayesian active learning selects tests to resolve a decision under uncertainty \cite{javdani}. Adaptive submodularity characterizes settings where learning more has diminishing returns \cite{esfandiari}. The closest scheduling comparisons study sequential evaluation of Boolean functions and AND--OR trees \cite{hellerstein,greiner}. A standard fixed permutation for Boolean evaluation processes each test in order until the function value is determined \cite{hellerstein}. Ordered decision diagrams allow paths to omit variables while respecting one relative order \cite{bryant}. We measure worst-case expected paid queries at a specified AUC on separate evaluation labels. Both fixed classes permit early stopping and pretrial mixtures. One skips queries with known answers. The other can also discard an uncertain query. At its AUC ceiling our second construction reduces to exact Boolean evaluation on a restricted response domain. Our results identify the five-to-six-profile boundary, the effect of repeated positions and the robust cost frontier below the ceiling.

We evaluate the two decisions separately. A locked cognitive test analysis uses a fixed bank of distinct items and forecasts whether the strongest preordering has a material cost disadvantage. Two code-modulated visual evoked potential archives use recorded stimulus bits on disjoint query and evaluation frames \cite{thielen15,thielen21}. They show how discretionary skipping and repeated positions change the comparison for the same codebooks. Census examines direction certification in a previously studied split. Two independent tabular tasks test whether such certification translates into an AUC gain.

\section*{Results}

\subsection*{When answer-dependent query order has value}

Consider a finite hidden state \(h\). Each paid query asks whether \(h\) belongs to a known subset. A query response profile is the vector of all available exact answers. The policy ranks separate binary evaluation events at the end of a trial. Two profiles in the same current set may require different evaluation rankings. A query improves the immediate expected AUC exactly when the two answers admit opposing preferences for at least one pair of events, weighted by their branch masses (equation~\ref{eq:gain}). A query with zero immediate gain can expose such a disagreement to a later query.

\begin{proposition}[Preordered equivalence]
Suppose queries have equal costs and reveal their binary answers exactly. Take a deterministic adaptive policy that asks only informative queries and for which every internal split has at most one child with three or more possible response profiles. A preordered policy with logical skips and early stopping attains the same paid cost and terminal information on every profile. Consequently, on any library with at most five possible response profiles, the feasible ranking and cost performances of the two classes agree under any common prior ambiguity set, including mixtures over policies and a pathwise query cap.
\end{proposition}

At each query, put the order for the larger child first. On the smaller branch, a singleton needs no further verification, and a two-state branch needs at most one further answer. If the adaptive policy continues on that pair, the first question in the larger child's order that splits the pair supplies the required information. If the order contains no such question, append one that splits the pair. Questions that are constant on a branch are skipped for free. A branch that would stop does so before paying for any subsequent question. Induction down the tree preserves the terminal information and total paid cost on every state. Copying the original terminal ranking at each resulting leaf then preserves performance simultaneously under every prior. The exhaustive check compared \SmallStatePaths\ state paths for all complementary query masks on two to five states.

Six states suffice for strict separation when a preordered policy skips only logically resolved queries. Let the three queries have positive sets \(\{0,1,2\}\), \(\{0,5\}\) and \(\{2,3\}\). There are two complementary evaluation events and the first is positive on \(\{0,3\}\). Under the uniform prior the optimal no-query AUC is \(2/3\). Each query alone leaves the expected terminal AUC at \(2/3\). After the first three-against-three split, the useful second query differs by branch. At AUC 0.80 with each prior probability rounded to 0.17, the optimal worst expected costs are \(14/17\) for adaptive verification and \(3269/3400\) for preordering with logical skips. Discretionary skips let a fixed list take a different second query on the two branches, recovering \(14/17\).

A second construction separates the classes even when preordering permits discretionary skips. Six query response profiles combine two contexts and the three diagnostic patterns \((0,0),(1,0),(1,1)\), with \(b\le a\). The target is a Boolean function of the profile. An independent evaluation tag sets the achievable AUC ceiling at 0.80, at which the query path must determine the function. The tag contributes uncertainty only at evaluation. The contexts favour opposite diagnostic orders, and both have paths requiring both diagnostics. With one reserved position per distinct mask and probabilities rounded to two decimals, optimal worst-case expected paid queries at AUC 0.80 are 2.410 and 2.655, an exact difference of \(49/200\). The exact cost frontier also separates the classes below the ceiling. At 0.75 the saving is \(1649/21320\). At 0.65 the two optimal costs are \(19/20\) (Table~\ref{tab:frontier}).

\begin{table}[htbp]
\centering
\caption{Exact worst-case expected paid queries at selected AUC targets in the second six-profile construction. Each distinct mask has one reserved position, the cap is three, and preordering allows discretionary skips. The optimal zero-query robust AUC is \(49/90\). Values are shown to five decimal places.}
\label{tab:frontier}
\small
\begin{tabular}{@{}rrrr@{}}
\toprule
Target AUC & Adaptive & Preordered & Saving \\
\midrule
0.650 & 0.95000 & 0.95000 & 0.00000 \\
0.750 & 1.92192 & 1.99927 & 0.07735 \\
0.798 & 2.39048 & 2.62555 & 0.23507 \\
0.800 & 2.41000 & 2.65500 & 0.24500 \\
\bottomrule
\end{tabular}
\end{table}

\subsection*{A calibration forecast on independent cognitive test responses}

We used the 16 documented cognitive assessment items of ICAR16 \cite{condon,psychtools}. The form model reserves one position per distinct question. The two lower-numbered reasoning, letter-series and rotation items in each family form the six-question bank. The remaining ten item responses provide evaluation outcomes, with at most three paid questions per examinee. From 1,248 complete records, 832 were assigned to calibration and 416 to evaluation by a hash of the archived row number. The target AUC 0.73691 was set from calibration before evaluation using the zero-query reference and a common fixed three-query policy as anchors. The form and evaluation procedure were locked before examining responses.

The original calibration analysis was inconclusive at the prespecified 0.05-question threshold. Both classes had reference cost 1.22839 questions and the rounded-release saving interval was \([0,0.13000]\). After calibration and before reading the holdout responses, we fixed a supplementary prediction using scenarios that respectively minimize AUC and maximize cost for each selected frozen mixture. The interval for the difference between the two robust optima narrowed to \([0,0.02647]\), using outward rounding. Separately, the frozen mixtures agreed on every held-out examinee. Each averaged 1.36054 queries and AUC 0.73617 (paired-bootstrap marginal 95\% interval 0.71973 to 0.75392), with a point AUC below the locked target of 0.73691. Reoptimization on the held-out empirical law gave the same minimum of about 1.18124 questions at that target for both classes. Both attained a ceiling of 0.77837 under the three-query cap. The empirical class comparison was consistent with a saving below 0.05.

\subsection*{Savings across personalized stimulus codebooks}

The first code-modulated stimulus archive contains individually selected codebooks for 36 intended targets \cite{thielen15,donders15,nemar15}. We used one development participant to verify the source event parser. For each of the \NLayouts\ other participants, the first run identified the codebook and provided the rounded prior. Both policies were frozen before opening two further runs per participant. All 11 codebooks differed after removing the ordering of target indices. The first 63 bits of the 126-frame cycle were queryable and the last 63 were used to assess within-trial AUC. Recorded event bits supplied the answers and evaluation labels. Each trial retained its original intended target.

\begin{figure}[!tbp]
\centering
\includegraphics[width=\linewidth]{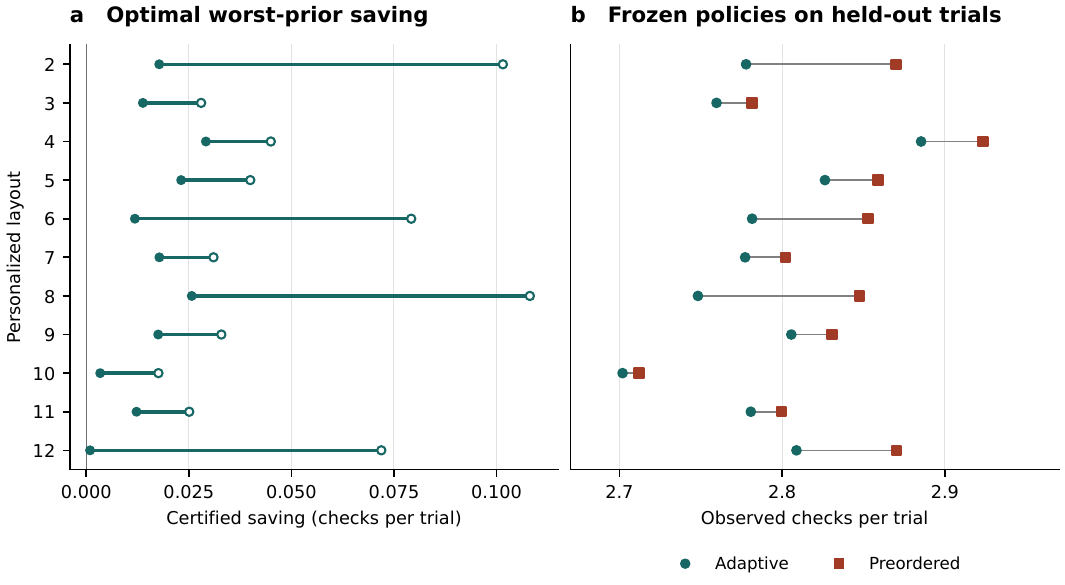}
\caption{Verification costs across 11 personalized stimulus codebooks with exact replies. Identical and complementary query masks share one representative, and the preordered comparator uses logical skips. \textbf{a}, Optimization bounds on the saving in optimal worst-prior expected cost for the same three-decimal release and target mean AUC 0.80. \textbf{b}, Mean paid costs of two frozen feasible strategies over two evaluation runs and 72 trials per layout. Both attained the target on every layout.}
\label{fig:layouts}
\end{figure}

Across \NTrials\ trials, the adaptive policy and the preordered policy with logical skips used \MeanActive\ and \MeanFixed\ verifications per trial, attaining AUCs of \AUCActive\ and \AUCFixed, respectively. Both used at most six paid responses on any observed path. The mean saving between these two feasible policies was \ObservedSaving. The certified mean interval for the optimal worst-prior saving against preordering with logical skips was \([\SavingsLower,\SavingsUpper]\). Every personalized layout had a positive lower bound for this comparison (Fig.~\ref{fig:layouts}). The comparison integrated the pretrial randomization on all observed trials.

The independent offline calculator archive used a 20-target codebook and a separate experiment \cite{thielen21,donders21,nemar21}. For one holdout participant and 100 trials the uniform-prior optimum was \CalculatorActive\ adaptive verifications and \CalculatorFixed\ preordered verifications at exactly 0.80 AUC. The three-decimal prior sensitivity analysis certified a saving in \([\CalculatorRobustLower,\CalculatorRobustUpper]\). With two decimal places, the available native-codebook bounds in both archives included zero. Standard row--column spelling supplies a structural contrast. Its best adaptive and preordered costs coincide at AUC 0.80 at any known prior, as certified by a one-query gain bound and a finite set of linear programs (Supplementary Methods). The replay samples had balanced target frequencies and the observed cycles matched the frozen codewords. The personalized layouts test distinct query geometries while the held-out runs check that their stimulus annotations carry over to new trials.

\subsection*{Discretionary skipping narrows the native cost comparison}

We repeated the personalized comparison with the stronger preordered class, using the same calibrated masks and allowing an uncertain result to be skipped before proceeding. All 11 layouts admitted a preordered strategy that reached exactly the optimal adaptive cost at the uniform reference prior and AUC 0.80. Under the three-decimal ambiguity sets, the mean optimal saving against this class lay in \([0,0.00780]\). These certificates use calibration codebooks and follow the frozen logical-skip comparison. Allowing the physically available repetitions of a mask supplied another fixed-list construction. It reproduced the cost and terminal AUC of both frozen adaptive mixtures on all 792 recorded trials, including 3,168 component replays. The two original codebook pilots, including the independent 20-target archive, likewise attained equal nominal optima with discretionary skips. Their repeated-frame lists reproduced the original 36 and 100 trial outcomes and costs.

We also considered a synthetic independent symmetric flip channel. At the same AUC target and path cap, the optimal worst-case expected cost under a channel with distinguishable output mass \(\gamma\) is at least the corresponding exact-reply optimum divided by \(\gamma\) (Supplementary Methods). With logical skips and flip probability 0.20\%, the refined bound certifies a positive saving on five layouts and an equal-layout mean saving of at least 0.00253. These results use a specified error channel and common calibrated priors. The recorded evaluations use exact stimulus bits.

\subsection*{Shared integer constraints identify additional score directions}

We selected and weighted 16 binary terms from three-decimal calibration moments in Census-Income (KDD) \cite{census}. On 128 label blocks of four cases and four controls, a rule using marginal constraints and feature identities obtained mean AUC 0.75868 and certified all blocks. The real-valued covariance graph connected 127 direction columns and gave AUC 0.76792 on the same 700 cases and 700 controls. It certified a direction in 124 blocks. The width-matched integer intersections also certified 124. Sharing integer marginals across relations with the same 127-column direction statistic certified all 128 blocks with identical point scores (Table~\ref{tab:census}). Using all 128 columns in the direction statistic gave a point AUC of 0.76330 after propagation. These previously studied evaluation rows support a development analysis of direction certification.

\begin{table}[htbp]
\centering
\caption{Census development reanalysis using eight deployment labels. All arms use 16 terms and weights selected from the rounded release. For the shared-constraint arms, propagation covers the 128-column dictionary and the displayed width is the number of columns in the direction statistic. The certification-only score assigns zero weight to an undecided component. The last column counts blocks with every deployed direction certified.}
\label{tab:census}
\small
\begin{tabular}{@{}lrrr@{}}
\toprule
Direction information & Point AUC & Certified-score AUC & Certified / 128 \\
\midrule
Separate orientation & 0.72866 & 0.72866 & 19 \\
Margins and feature identities & 0.75868 & 0.75868 & 128 \\
Real intersections, 127 columns & 0.76792 & 0.76792 & 124 \\
Integer intersections, same 127 columns & 0.76792 & 0.76792 & 124 \\
Integer intersections, 128 columns & 0.76792 & 0.76561 & 123 \\
Shared integer constraints, 127 columns & 0.76792 & 0.76792 & 128 \\
Shared integer constraints, 128 columns & 0.76330 & 0.76330 & 128 \\
\bottomrule

\end{tabular}
\end{table}

In two independent tabular tasks, all prespecified methods stayed below mean AUC 0.80 through 48 labels for online purchase prediction, or reached 0.80 at the first tested budget of four labels for dry-bean classification \cite{shop,bean}. On the same direction columns, the real and integer constraints gave identical point directions in all tested configurations. In purchase prediction, three-digit integer constraints added one certificate at each of the four-, eight- and 16-label budgets. At the two lower budgets the newly certified direction was the reverse of the higher-AUC orientation on evaluation. Supplementary Tables~S1 and S2 report the complete budget and precision grid. A direction can be stable across a release's compatible calibrations while the small deployment sample points the score away from the higher-AUC orientation.

\section*{Discussion}

Rounded releases transmit constraints on a ranking problem. In Census, shared integer counts resolved four remaining direction ambiguities for a fixed scoring rule. The independent tabular results show that resolving release ambiguity alone can leave the target AUC unattainable, already attainable at the minimum budget, or sensitive to the direction estimated from the small labeled sample. These outcomes identify separate roles for the calibration release, the deployed model and the new labels.

For sequential verification, the query profiles and permitted skips jointly determine the value of changing order. Branch-specific conflicts can create a gap with one reserved position per distinct mask. The list \((\text{context},a,b,a)\) removes the conflict in our construction. It reserves two positions for \(a\) while each path pays for \(a\) at most once. This distinction between room in the form and questions paid on a path defines the setting in which to use the single-position result. Our ICAR16 prediction concerns the difference between two robust optima under the rounded release. The rounding box covers uncertainty due to rounding, and the held-out empirical law gives a separate test of the class comparison on recorded replies. Assessing changes in replies or time costs across administrations requires prospective measurement.

All recorded stimulus comparisons shared the codebook and exact replies. The two archives use related stimulation paradigms, and provide a setting in which the effect of admitting discretionary skips can be separated from the effect of the calibration release. We selected these settings through an exploratory search for verifiable partitions and froze the original policies before opening the evaluation runs. The reported budget counts additional responses on a trial, with calibration runs accounted for separately. Prospective accuracy and annotation savings with noisy measurements or natural intentions need independent evaluations with recorded targets and an explicit description of which tests may be skipped or repeated.

\section*{Methods}

\subsection*{Rounding and common-table direction certification}

For Census the balanced calibration used 1,000 rows per class. A binary feature \(j\) has pooled count \(t_j\), absolute class difference \(d_j\), and class counts \((t_j\pm s_jd_j)/2\) in an orientation \(s_j\). Candidate marginals obey parity and the finite-integer rounding intervals implied by the released pooled centre and covariance diagonal. We select the 16 features with the largest compatible lower endpoints of \(d_j\), using the interval midpoint and then the dictionary index to resolve ties. We use the midpoint of the compatible absolute log-odds interval as the term weight. The release encodes a fixed 128-column binary interaction dictionary.

For a given relative sign and two candidate marginals, the exact within-class covariance formula bounds the pooled intersection count. Each class must also satisfy its Fr\'echet bounds. The real reference admits a real-valued intersection in this range. The integer relation contains only pairs with an allowable integer intersection. Relative sign edges and dictionary identities give the components used by each method. Our propagation shares every marginal state across all incident relations and shares a count when features represent the same product. It deletes states with no support in an incident relation. By induction a marginal vector from a compatible calibration table survives. Using the same initial marginals and graph, the propagated integer marginals lie inside the real-marginal outer bound. This necessary-condition relaxation provides a conservative likelihood interval and may retain combinations without a common table. Supplementary Methods give the count formula.

We use the four case and four control feature counts in each of 128 previously defined learning blocks to evaluate the component orientation statistic. The statistic is a signed sum of the direct count differences multiplied by the compatible log-odds. The midpoint of its interval sets the point direction. An interval lying strictly to one side of zero certifies the direction over the retained calibrations. The point scoring process only reads the rounded release and direct counts before freezing the scores. The evaluation rows enter a separate process. We use half credit for ties and compute the mean of the paired block AUCs.

For the independent tabular tasks the split uses a hash of the source row within class after removal of duplicate predictor vectors. We exclude PageValues from the purchase predictors. The binary dry-bean task compares DERMASON with the remaining classes. The calibration and test sizes are 512 and 384 per class. Each task has 24 disjoint deployment blocks, with nested balanced quotas of 4, 8, 16, 32 and 48 labels. The common 16-term score uses three-, four- and six-decimal releases. The baseline grid compares separate orientation, marginal identities, width-matched real and integer intersections, full integer intersections, and equal-strength ridge using the same score terms. All AUCs and role definitions were independently replayed.

\subsection*{Terminal ranking and verification cost}

Let \(r\) denote a calibration release and \(\Pcal(r)\) the probabilities compatible with it. For a policy \(\pi\) with at most \(b\) paid replies on every path, write \(A(p,\pi)\) for expected within-trial AUC and \(C(p,\pi)\) for expected verification cost under \(p\). The optimal robust budget for a policy class \(\Pi\) is
\begin{equation}
C^*_{\Pi}(\tau;r)=\inf_{\pi\in\Pi}\left\{\sup_{p\in\Pcal(r)} C(p,\pi)\ :\ \inf_{p\in\Pcal(r)}A(p,\pi)\ge\tau\right\}.
\label{eq:cost}
\end{equation}
The two extrema can occur at different priors. The policy may draw a deterministic decision tree at the start of a trial. A target is a constraint on mean AUC. The path cap separately bounds every realization of the number of replies.

The evaluation bit of state \(h\) at frame \(i\) is \(y_{hi}\). There are \(P_h>0\) positive and \(N_h>0\) negative evaluation frames. At a node, let \(S\) be the surviving states and set
\[
m_i(S)=\sum_{h\in S}\frac{p_h y_{hi}}{P_hN_h},\qquad W(S)=\sum_{h\in S}p_h.
\]
For two frames the difference in expected concordance between the two possible orders is \(m_i(S)-m_j(S)\). Ordering each pair in the same direction as this difference is feasible by sorting \(m_i(S)\). The unnormalized optimal terminal utility is therefore
\begin{equation}
U(S)=\tfrac12 W(S)+\tfrac12\sum_{i<j}\lvert m_i(S)-m_j(S)\rvert.
\label{eq:utility}
\end{equation}
For a query that divides \(S\) into \(S_0,S_1\), put \(d_{k,ij}=m_i(S_k)-m_j(S_k)\). Subtracting the stop value from the two child stop values gives
\begin{equation}
U(S_0)+U(S_1)-U(S)=
\sum_{i<j:~d_{0,ij}d_{1,ij}<0}\min\bigl(\lvert d_{0,ij}\rvert,\lvert d_{1,ij}\rvert\bigr).
\label{eq:gain}
\end{equation}
This identity follows from the absolute-value triangle inequality and identifies the pairs for which the reply changes the terminal ordering.

At verification price \(\lambda\), a dynamic program maximizes \(\E[A-\lambda C]\). At each state and remaining cap it compares \(U(S)\) with the child support values minus \(\lambda W(S)\). With logical skips alone, the next paid query in a fixed order is its first informative entry. An adaptive policy may choose among all informative queries. Both classes can stop and produce any terminal ordering, so their optimal support uses equation~\eqref{eq:utility}. We merge a query with its complement and retain a representative. The cost depends on paid replies, and each repeated question has a logically known answer after its first acquisition.

\subsection*{Certificates for preordering with logical skips}

In a search over preordered lists, once the prefix ends we use the adaptive support as an upper bound on any extension of that prefix. Best-first expansion retains a certified upper bound on the full class that includes unfinished prefixes when the computation stops. A preordered policy found in the search gives a feasible point. Mixtures of such points give upper bounds on the cost needed for a specified AUC. To lower-bound the robust cost it is sufficient to lower-bound the cost at one compatible reference prior. We use the uniform reference when the rounded release admits it.

We sharpen the support bound by scoring separately the policies that start a paid query. Let \(A_0\) be the best reference-prior AUC with zero queries. Suppose all deterministic preordered policies that start a paid query satisfy \(A-\lambda C\le A_0-\delta\) for some \(\delta\ge0\). A mixture of such policies and policies that stop immediately has paid-query initiation probability \(z\). Its AUC is at most \(A_0+z(1-A_0)\) and its support is at most \(A_0-z\delta\). For \(\tau>A_0\), this implies
\begin{equation}
C_{\mathrm{pre}}^*(\tau;r)\ \ge\ \frac{\tau-A_0}{\lambda}\left(1+\frac{\delta}{1-A_0}\right).
\label{eq:paid}
\end{equation}
The forced-initiation search prescribes the first informative query and permits early stopping thereafter. We use at most 750 prefix expansions per price. The support of the enumerated preordered class in the six-state example provides a separate check of this computation. Prefix bounds give cost intervals when the optimal value is unresolved. We take the maximum of certified lower bounds and the minimum of feasible upper bounds.

The rounded prior set is a closed box intersected with the simplex, with half a rounding unit on either side of each released fraction. For the larger codebooks we use a two-policy mixture derived from the nominal support policies as a feasible candidate. At each mixture weight, allocating the remaining probability in order of the linear coefficients gives an exact worst AUC and maximum cost over the box. A prior that violates the AUC target yields a linear constraint on the mixture probability. We update the mixture weight until no violation remains or the pair is infeasible, then evaluate the maximum cost separately. The bound on the optimal saving subtracts the two class cost intervals. This certificate compares the full classes even when their feasible strategies use only a small subset of policies.

\subsection*{Recorded stimulus evaluation}

The cap was eight and the target AUC was 0.80. In both archives the chosen evaluation unit was a complete 126-bit stimulus cycle in a trial. Target markers and onset gaps provided the trial boundaries. Early bits were returned only for the chosen frames during replay. Late bits were used for AUC. Each personalized codebook was identified from 36 calibration trials. Each evaluation participant contributed 72 trials from two separate runs. Terminal scores and both pretrial mixtures were frozen from codebooks and the three-decimal release before opening those runs. For the 20-target experiment the published codebook and the uniform design prior specified the learning inputs. A separate development participant supported the event parsing and a different participant supplied all five offline evaluation runs. We integrated the known mixture weights over each episode exactly. The independent audit counted concordant pairs with half weight on ties, checked every fixed query schedule and verified the rounded-prior linear extrema by dual thresholds.

\subsection*{A two-scenario lower bound}

Let \(d_A,d_C\) be any two laws compatible with the same release. For \(\lambda>0\), define \(H_{\Pi}(\lambda;d_A,d_C)=\sup_{\pi\in\Pi}\{A(d_A,\pi)-\lambda C(d_C,\pi)\}\). Every robust-feasible policy attains \(A(d_A,\pi)\ge\tau\) and its worst cost is at least \(C(d_C,\pi)\). Therefore,
\begin{equation}
C^*_{\Pi}(\tau)\;\ge\;\frac{\tau-H_{\Pi}(\lambda;d_A,d_C)}{\lambda}.
\label{eq:two}
\end{equation}
The support recursion uses the evaluation law \(d_A\) in terminal rankings and the profile mass under \(d_C\) at each paid node. For a fixed list, let \(V(S,k,b)\) denote the support from profile set \(S\), list position \(k\) and remaining budget \(b\). With a position and budget remaining, discretionary skipping takes the maximum of three choices. Stopping gives \(U_A(S)\). Free skipping gives \(V(S,k+1,b)\). Purchasing the answer gives
\[
V(S\cap Q_k,k+1,b-1)+V(S\setminus Q_k,k+1,b-1)-\lambda\Pr_{d_C}(S).
\]
The full preordered support maximizes over all permitted lists. The adaptive recursion instead maximizes over all eligible next queries. The ordering and stopping decisions use the same answer history in both terms of the support. For the cognitive test we took a minimum-AUC compatible law and a maximum-cost compatible law for each chosen frozen mixture, before replay. Evaluating the support over the complete class under those two laws gives a lower bound on the robust cost under the specific rounded release. A feasible preordered mixture gives the upper bound for the predicted difference between class optima.

\subsection*{Independent cognitive test protocol}

The archived ICAR16 items include reasoning, letter series, matrix reasoning and spatial rotations. Eligibility used complete responses alone. The qualifying count and item identifiers were available before locking the analysis. The form constrained each query to one reserved position, with no waiting fee and unit cost per answered item. Recorded binary answers were replayed as fixed across hypothetical orders. Each evaluation item contributes two alternative events, correctness and incorrectness, with exactly one positive. Ranking all 20 events thus gives ten positives and ten negatives for every examinee.

The calibration release rounded 64 profile probabilities and conditional item-correctness means to three decimals after adding Jeffreys half-counts. Half-unit boxes bound rounding and are intersected with the simplex for profile probabilities. The lower anchor was the no-query reference AUC (0.68418). The upper anchor was the largest conservative AUC lower bound among the shared three-item fixed forms (0.76327). We placed the target two-thirds of the way between them. A policy-class gap of 0.05 questions was the threshold for a practical saving. We used 2,000 paired row-bootstrap draws on frozen policies and evaluated all class optima on the held-out empirical law in a distinct calculation. Supplementary Methods specify the recorded fit, refinements and verification.

\paragraph{Data availability.}
The tabular datasets are available from the UCI Machine Learning Repository \cite{census,shop,bean}. The ICAR16 responses come from the \texttt{ability} dataset in the public \texttt{psychTools} release version 2.6.4 \cite{psychtools}. The two stimulus data collections are available through the Radboud Data Repository \cite{donders15,donders21}. The standardized event archives used in the main replays are supplied by NEMAR and pinned to source commits in the artifact manifest \cite{nemar15,nemar21}. Supplementary Information specifies the archive versions, data roles and label budgets. Source data for Fig.~\ref{fig:layouts} are supplied with the reproducibility artifact.

\paragraph{Code availability.}
The reproduction artifact contains the release, fitting, search and evaluation code, together with commands that recover the numerical tables and figure and compare them with the archived receipts.

\paragraph{AI assistance.}
Generative AI assisted with code implementation, mathematical review and drafting. The data processing, policy evaluations and independent numerical audits are documented in the reproducibility artifact.

\clearpage
\section*{Supplementary Information}
\setcounter{table}{0}
\renewcommand{\thetable}{S\arabic{table}}
\renewcommand{\theHtable}{S\arabic{table}}
\setlength{\textfloatsep}{14pt plus 2pt minus 4pt}
\setlength{\floatsep}{12pt plus 2pt minus 4pt}
\renewcommand{\topfraction}{0.90}
\renewcommand{\bottomfraction}{0.65}
\renewcommand{\textfraction}{0.07}
\renewcommand{\floatpagefraction}{0.80}

\section*{Independent tabular comparisons}

Tables~\ref{tab:shop} and \ref{tab:bean} list the 30 combinations of release precision and label budget for the two independent tasks. Roles within each class are generated by a deterministic hash of original row identifiers after deduplication. The same class composition is used for each paired evaluation. The two tasks each use 1,024 calibration labels, 768 evaluation labels and 24 separate deployment blocks. Calibration and evaluation labels have separate information roles from the deployment budget.

\begin{table}[htbp]
\centering
\caption{All point AUCs for purchase prediction with the UCI Online Shoppers dataset. PageValues is excluded. I-full uses every eligible direction column. I and R share the same direction columns and integer marginal candidates. Ridge receives the same selected terms and direct labels.}
\label{tab:shop}
\small
\begin{tabular}{@{}rrrrrrrr@{}}
\toprule
Digits & Labels & Separate & Margins & R matched & I matched & I-full & Ridge \\
\midrule
3 & 4 & 0.62082 & 0.64035 & 0.64080 & 0.64080 & 0.64080 & 0.59937 \\
3 & 8 & 0.65794 & 0.69182 & 0.69360 & 0.69360 & 0.69360 & 0.62593 \\
3 & 16 & 0.69218 & 0.70942 & 0.71120 & 0.71120 & 0.71120 & 0.65331 \\
3 & 32 & 0.69822 & 0.71075 & 0.71120 & 0.71120 & 0.71120 & 0.67659 \\
3 & 48 & 0.70468 & 0.71097 & 0.71120 & 0.71120 & 0.71120 & 0.69102 \\
4 & 4 & 0.62082 & 0.64080 & 0.64080 & 0.64080 & 0.64080 & 0.59940 \\
4 & 8 & 0.65794 & 0.71120 & 0.69360 & 0.69360 & 0.69360 & 0.62592 \\
4 & 16 & 0.69218 & 0.71120 & 0.71120 & 0.71120 & 0.71120 & 0.65330 \\
4 & 32 & 0.69822 & 0.71120 & 0.71120 & 0.71120 & 0.71120 & 0.67660 \\
4 & 48 & 0.70468 & 0.71120 & 0.71120 & 0.71120 & 0.71120 & 0.69103 \\
6 & 4 & 0.62082 & 0.64080 & 0.64080 & 0.64080 & 0.64080 & 0.59940 \\
6 & 8 & 0.65794 & 0.71120 & 0.69360 & 0.69360 & 0.69360 & 0.62592 \\
6 & 16 & 0.69218 & 0.71120 & 0.71120 & 0.71120 & 0.71120 & 0.65330 \\
6 & 32 & 0.69822 & 0.71120 & 0.71120 & 0.71120 & 0.71120 & 0.67661 \\
6 & 48 & 0.70468 & 0.71120 & 0.71120 & 0.71120 & 0.71120 & 0.69102 \\
\bottomrule

\end{tabular}
\end{table}

\begin{table}[htbp]
\centering
\caption{All point AUCs for DERMASON versus other classes with the UCI Dry Bean dataset. The arms and roles are the same as in Supplementary Table~\ref{tab:shop}.}
\label{tab:bean}
\small
\begin{tabular}{@{}rrrrrrrr@{}}
\toprule
Digits & Labels & Separate & Margins & R matched & I matched & I-full & Ridge \\
\midrule
3 & 4 & 0.96524 & 0.97322 & 0.97322 & 0.97322 & 0.97322 & 0.94857 \\
3 & 8 & 0.97279 & 0.97322 & 0.97322 & 0.97322 & 0.97322 & 0.96617 \\
3 & 16 & 0.97338 & 0.97322 & 0.97322 & 0.97322 & 0.97322 & 0.97103 \\
3 & 32 & 0.97322 & 0.97322 & 0.97322 & 0.97322 & 0.97322 & 0.97246 \\
3 & 48 & 0.97322 & 0.97322 & 0.97322 & 0.97322 & 0.97322 & 0.97347 \\
4 & 4 & 0.96524 & 0.97322 & 0.97322 & 0.97322 & 0.97322 & 0.94857 \\
4 & 8 & 0.97279 & 0.97322 & 0.97322 & 0.97322 & 0.97322 & 0.96617 \\
4 & 16 & 0.97338 & 0.97322 & 0.97322 & 0.97322 & 0.97322 & 0.97103 \\
4 & 32 & 0.97322 & 0.97322 & 0.97322 & 0.97322 & 0.97322 & 0.97245 \\
4 & 48 & 0.97322 & 0.97322 & 0.97322 & 0.97322 & 0.97322 & 0.97348 \\
6 & 4 & 0.96524 & 0.97322 & 0.97322 & 0.97322 & 0.97322 & 0.94857 \\
6 & 8 & 0.97279 & 0.97322 & 0.97322 & 0.97322 & 0.97322 & 0.96617 \\
6 & 16 & 0.97338 & 0.97322 & 0.97322 & 0.97322 & 0.97322 & 0.97103 \\
6 & 32 & 0.97322 & 0.97322 & 0.97322 & 0.97322 & 0.97322 & 0.97245 \\
6 & 48 & 0.97322 & 0.97322 & 0.97322 & 0.97322 & 0.97322 & 0.97348 \\
\bottomrule

\end{tabular}
\end{table}

At three decimals and eight labels, full integer minus ridge had paired mean AUC differences of \(+0.06766\) for purchase prediction and \(+0.00705\) for dry-bean classification. The respective first-order paired 95\% intervals were \([0.03062,0.10470]\) and \([0.00303,0.01107]\), conditional on the shared calibration. The width-matched real and integer arms had identical point directions in the entire grid. For the purchase task, the additional certificates at four, eight and 16 labels changed certificate-only mean AUC by \(-0.00880,-0.00880,+0.00880\), respectively. The plant morphology task therefore shows a strong score at the first budget, while the purchase task supplies a negative result for the target. The paired analysis results and block-specific scores accompany the data roles in the reproduction package.

\section*{Personalized codebooks and rounding precision}

Table~\ref{tab:layouts} lists the full participant roster that supplied the 2015 evaluation. For each participant we used the first BIDS run for calibration. We froze the order, query trees, stop decisions, scores and mixture probabilities before opening the two evaluation runs. Each run contained 36 trials and 18,144 event rows. We extracted the first 126 bits from each native intended-target episode. The 11 layouts represent different selections of codewords even after removing the target numbering. The newly evaluated trials share the balanced original schedule. The figure and table use one equal-weight contribution per layout.

\begin{table}[htbp]
\centering
\caption{Complete held-out roster. The preordered policies use logical skips with one representative per pair of complementary masks. Bounds apply to the optimal difference in worst-prior expected costs for the shared three-decimal release and target mean AUC 0.80 and are rounded outward. Observed costs and AUCs come from the frozen feasible policies.}
\label{tab:layouts}
\small
\begin{tabular}{@{}rrrrrrrr@{}}
\toprule
Layout & Trials & Saving (lo) & Saving (hi) & Active cost & Fixed cost & Active AUC & Fixed AUC \\
\midrule
2 & 72 & 0.01778 & 0.10156 & 2.77785 & 2.87009 & 0.800455 & 0.800485 \\
3 & 72 & 0.01380 & 0.02801 & 2.75969 & 2.78149 & 0.800322 & 0.800355 \\
4 & 72 & 0.02916 & 0.04499 & 2.88541 & 2.92338 & 0.800424 & 0.800367 \\
5 & 72 & 0.02311 & 0.04000 & 2.82632 & 2.85886 & 0.800434 & 0.800429 \\
6 & 72 & 0.01185 & 0.07921 & 2.78157 & 2.85271 & 0.800362 & 0.800403 \\
7 & 72 & 0.01782 & 0.03102 & 2.77728 & 2.80193 & 0.800398 & 0.800329 \\
8 & 72 & 0.02572 & 0.10813 & 2.74828 & 2.84768 & 0.800403 & 0.800430 \\
9 & 72 & 0.01753 & 0.03294 & 2.80565 & 2.83062 & 0.800395 & 0.800366 \\
10 & 72 & 0.00339 & 0.01759 & 2.70197 & 2.71206 & 0.800337 & 0.800312 \\
11 & 72 & 0.01225 & 0.02511 & 2.78076 & 2.79972 & 0.800334 & 0.800333 \\
12 & 72 & 0.00092 & 0.07193 & 2.80884 & 2.87040 & 0.800371 & 0.800578 \\
\bottomrule

\end{tabular}
\end{table}

The 2015 single-participant pilot and the 2021 calculator calibration sensitivity are shown in Table~\ref{tab:sensitivity}. The single-participant 2015 pilot used original Donders trial targets and a reconstructed codebook. The 11-person extension used standardized NEMAR events. These analyses trace to the same underlying study. The 2021 experimental archive came from a separate study, which used a distinct 20-target codebook. Its evaluation participant contributed 100 offline trials. All 100 directly observed cycles matched the fixed codebook and intended marker. The original source also describes an online free-spelling task. Per-trial independent intent labels for that task remain unverified in the available metadata. The evaluation here uses the offline trials with known intended targets.

\begin{table}[htbp]
\centering
\caption{Sensitivity to prior precision on the two original codebooks and the first six-state construction, using a logical-skip preordered comparator. Each distinct mask has one representative. Each entry concerns its specified release, with target AUC 0.80 and a cap of eight. The first two columns of results give intervals for optimal worst-prior savings. The first six-state optima close exactly.}
\label{tab:sensitivity}
\small
\begin{tabular}{@{}rrrr@{}}
\toprule
Digits & 2015 original pilot & 2021 calculator & Six-state saving \\
\midrule
2 & $[0.00000, 0.09296]$ & $[0.00000, 0.08786]$ & 469/3400 \\
3 & $[0.01386, 0.02839]$ & $[0.00908, 0.02229]$ & 44689/334000 \\
4 & $[0.02049, 0.02195]$ & $[0.01442, 0.01575]$ & 4446889/33340000 \\
\bottomrule

\end{tabular}
\end{table}

\section*{Supplementary Methods}

\subsection*{Exact count constraints for direction certification}

For two features with pooled marginal counts \(t_j,t_k\), class differences \(g_j,g_k\), and a pooled intersection \(T_{jk}\), the off-diagonal covariance of the two \(\{-1,1\}\) encodings, summed across classes and shrunk by the specified \(q=0.95\), is
\[
G_{jk}=\frac{4q}{n-1}\left(T_{jk}-\frac{t_jt_k+g_jg_k}{2n}\right).
\]
The two classwise intersections each have a feasible range from \(\max(0,c_{y,j}+c_{y,k}-n)\) to \(\min(c_{y,j},c_{y,k})\) given marginal counts \(c_{y,j}\) and \(c_{y,k}\). Their sum gives the pooled range. We intersect that range with the inverse image of the rounded covariance. A true integer count must lie in this intersection. In the real-valued relation the same interval can contain any real number. Pooled centres are \((t_j+1/2)/(2n+1)\). The diagonal uses the known diagonal ridge \(10^{-6}\) in addition to the sum of the two sample variances of the signed binary encoding. Rounding intervals are closed to conservatively retain exact ties.

The score uses the product of the two compatible endpoint odds ratios as a rational key, which is equivalent to using their mean log-odds as a weight. The orientation test is a sum of signed direct count differences multiplied by the corresponding log-odds. Each candidate log-odds interval is propagated coordinatewise. Transforming the interval by the required signed exponents allows the sign and tie cases to be checked by exact rational products. The integer method enforces necessary common-table conditions through shared variables rather than by enumerating every high-dimensional calibration table. It keeps every element of any genuinely compatible table. A remaining state of the relaxation is a lower-grade feasibility statement, while elimination from the relaxation rules out a calibration state.

All rating blocks, column masks, released ticks, propagated count states and AUC values are archived. At the matched width of 127 columns the unrefined graph had 124 of 128 certificates. In the pair-only ablation with shared marginals, the real-valued relations retained 617 marginal candidates and left four unresolved decisions. The integer relations selected one marginal candidate in each of the 127 columns and certified all four. The full analysis also checks exact feature product constraints. The calibration witness was built from the archived real table and supplies feasibility of its counts. The four added certificates include both polarities relative to the reference, as expected from the realized eight-label contrasts.

\subsection*{Exact verification certificate on six states}

The early questions are \(\{0,1,2\}\), \(\{0,5\}\) and \(\{2,3\}\). The two possible terminal rankings have AUC either 0 or 1 given a state. A tie has expected value \(1/2\) and is representable by mixing the two rankings. The adaptive enumeration branches on any informative mask. For each of the six possible fixed permutations, the fixed enumeration either stops or asks the first remaining informative mask. A node joins the children's per-state AUC vectors and adds one to the cost for its states. Identical vectors are merged before forming the convex hull.

For the two-decimal release 0.17, its closed probability polytope has six vertices with one coordinate 0.175 and the others 0.165. For each vertex the mixture's AUC is constrained to be at least \(4/5\) and its expected cost is constrained to be at most a common budget variable. The objective is to minimize that budget. The archived primal solutions have nonnegative policy weights summing to one. All vertex costs and AUCs are then checked with rational arithmetic. The dual inequality weights give a linear price for each column of the finite policy matrix. The slack of the tightest policy column determines the simplex multiplier. The rational dual lower bound matches the primal budget on both classes. The uniform optima \(4/5\) and \(14/15\) follow from the same enumeration with a single prior.

With discretionary skips the order \((\{0,1,2\},\{0,5\},\{2,3\})\) can implement the fully resolving two-query policy. On the first reply's positive branch it buys the second mask and stops. On the other branch it skips the second mask and buys the third. Combining this policy with zero-query prediction gives the same rounded-prior optimum as the adaptive class, \(14/17\).

\subsection*{Strict separation with discretionary skipping}

Use the following six query response profiles. The corresponding prior probabilities are rounded to two decimals and vary over the closed simplex box of radius 0.005 in each coordinate. The independent evaluation tag has two values, giving twelve complete configurations of query and evaluation labels.

\begin{center}
\begin{tabular}{@{}lrrrrrr@{}}
\toprule
State & 0 & 1 & 2 & 3 & 4 & 5 \\
\midrule
Context & L & L & L & R & R & R \\
Diagnostic \(a\) & 0 & 1 & 1 & 0 & 1 & 1 \\
Diagnostic \(b\) & 0 & 0 & 1 & 0 & 0 & 1 \\
Target \(Y\) & 1 & 0 & 1 & 0 & 1 & 0 \\
Rounded probability & 0.30 & 0.15 & 0.05 & 0.05 & 0.15 & 0.30 \\
\bottomrule
\end{tabular}
\end{center}

The three query masks return the context, \(a\) or \(b\). Each mask is available once. An independent tag \(Z\) has known probability \(11/20\), and the evaluation list is \((Y,1-Y,Z,Z,1-Z,1-Z)\). Queries disclose no information about \(Z\). Each evaluation list contains three positive and three negative entries. For a given posterior \(p=\Pr(Y=1)\), put \(u=|p-1/2|\). Sorting the posterior marginals gives terminal expected AUC
\[
\frac12+\frac{2u+2/5+8\max(u,1/20)}{18}.
\]
This is at most \(4/5\), with equality precisely when \(u=1/2\). Attaining mean AUC \(4/5\) requires every terminal branch with positive probability to resolve \(Y\). We verified the expression against all 720 possible rankings at seven posterior probabilities, including the thresholds of its piecewise linear form.

On each answer path the context must be bought because the same diagnostic pattern has opposite target labels across contexts. Both diagnostics remain relevant within each context. In context L, checking \(a\) first avoids buying \(b\) on state 0. In context R, checking \(b\) first avoids buying \(a\) on state 5. Context-first adaptive verification therefore costs \(3-p_0-p_5\) for every compatible prior. At each prior in the box the context-specific avoided-query mass is at least as large as for the alternative diagnostic order. Any adaptive program can move the context check before the diagnostics while keeping its original later decisions available within the original budget. The minimum cost at a fixed prior therefore attains its largest value 2.410 at an admissible prior with \(p_0=p_5=0.295\).

For any fixed-order policy with discretionary skips, consider the first diagnostic on its list. The second diagnostic alone leaves unresolved targets within either context, so the first diagnostic must be bought on every path. If \(a\) comes first, a verifier can avoid paying for \(b\) only on the \((0,0)\) states. If \(b\) comes first the corresponding saving occurs on the \((1,1)\) states. At prior \((59,31,10,10,31,59)/200\), the two avoided-query probabilities are both 0.345. Hence the cost is at least 2.655 for every full-resolution fixed policy and every pretrial mixture. The equal mixture of the two context-first fixed orders attains this bound over the entire box. The rounded robust adaptive and fixed costs are exactly 2.410 and 2.655. We check these budgets at all 20 box vertices and verify the common lower-bound prior separately.

An ambiguous leaf loses at least \(\frac{23}{45}\min(p,1-p)\) AUC relative to \(4/5\). The unnormalized deficit of any such leaf is at least \(23/1000\) because every state has prior mass at least \(9/200\). A mixture at AUC \(4/5-\epsilon\) can therefore assign at most \(1000\epsilon/23\) probability to unresolved trees. Multiplying the fixed lower bound by the remaining probability gives a positive cost separation at AUC 0.798, with a saving of at least \(13/920\).

The exact frontier improves this continuity bound. We calculate the conditional AUC pair given \(Y=0\) and \(Y=1\) for all 720 strict orderings of the six evaluation events. Tied scores are mixtures of strict ranks. A pair below the upper convex frontier can be replaced by a mixture with no smaller conditional AUC on either label. The four upper-frontier pairs are \((11,36)/45\), \((22,27)/45\) and their exchanges. With no queries an equal mixture of the middle two orders gives AUC \(49/90\) throughout the prior box. A compatible prior with \(\Pr(Y=1)=1/2\) gives the matching upper bound. We enumerate policies using the four rank pairs and use the maximizing ranking when the leaf already determines \(Y\). We retain 605 adaptive and 603 preordered vectors of profile-specific AUC and cost. The fixed enumeration includes each of the six mask permutations and every allowed stop or discretionary skip. For each target, a linear program requires the same mixture to satisfy the AUC constraint and cost ceiling at all 20 vertices. Rational primal and dual witnesses certify several exact costs, including \(4997/2600\) and \(8197/4100\) at AUC 0.75. With target AUC 0.65, both classes benefit from querying while sharing the same minimum cost.

\subsection*{Checking a preordered strategy with discretionary skips}

For distinct queries, draw a precedence edge for each ordered pair of queries on a common reply path of an active tree. A fixed list can reproduce the tree's paid queries and terminal ranking if and only if these path precedences are acyclic. Necessity follows from the total order of the list. For sufficiency, topologically sort the graph. At a recorded answer history, skip entries until the query prescribed by the tree, and replicate its stop and rank decisions at terminal histories. Each retained path is a subsequence of the list. If several physical frames yield a mask, suitably placed copies can reproduce additional collections of paths. For this variant we check subsequences against the number of copies of each mask actually present in the query frames. With unlimited copies, a preorder traversal of the full adaptive tree lists a position for every query node and contains every reply path as a subsequence. The fixed list can then reproduce the full adaptive policy by discretionary skipping.

To bound the cost of the once-per-mask class, an exact active value function gives a nonnegative local loss for each choice at each node. The full policy's support deficit is the sum of these unconditional local losses, weighted by the corresponding probability masses in the value function. We explore only trees below a specified support deficit, pruning if the accumulated losses exceed that threshold or the precedence graph contains a cycle. We separately evaluate the resulting preordered witnesses by dynamic programming with optional skips, and use the same ambiguity-set mixture calculation for a feasible robust upper bound. At the uniform reference prior the 11 personalized layouts all have an exact equality witness at AUC 0.80. With three-decimal uncertainty the average saving interval is \([0,0.00780]\). The additional native-frame lists independently reproduce all 3,168 component replays of the two adaptive mixtures over the same 792 observed trials. An analogous check matches the optimal uniform-prior costs in both original pilots and verifies 272 fixed-frame component replays over their 136 trials.

\subsection*{A lower bound for noisy verification}

Consider a known memoryless binary response channel with output laws \(K_0,K_1\). Write \(\gamma=\|K_0-K_1\|_{\mathrm{TV}}>0\). Its common output component has mass \(1-\gamma\) and is independent of the input bit. A noiseless simulator may draw in advance an independent selector and output for that component at each potential query. If a planned response is drawn from the common component, simulate it for free. Otherwise acquire the exact bit, and use the remaining conditional output law to generate the response seen by the original noisy strategy. The construction reproduces the original channel at every history.

For a preordered list, deleting the preselected common-component slots leaves a fixed order on the remaining slots. The simulator can still carry out the original stopping and skip rules, using its internally simulated outputs. Free skips for exact known answers can only reduce the number of acquisitions. The chance of a retained slot is \(\gamma\) conditional on paying for the corresponding noisy query, so the simulated expected cost is at most \(\gamma\) times the noisy cost at each prior. The same construction applies to adaptive selection. It preserves the joint law of the hidden state and terminal score and respects the original paid path cap. Thus the optimal noisy worst expected cost at the same AUC target is at least the optimal exact-reply cost divided by \(\gamma\). For symmetric flips with probability \(e\), \(\gamma=1-2e\).

We use the exact lower bound for preordering with logical skips and rescore query trees under the independent flip channel at the common uniform reference prior. The same prior box then verifies worst AUC and maximum cost of the resulting policy mixtures. A saving certificate subtracts the feasible noisy adaptive cost upper bound from the noisy preordered cost lower bound. For \(e=0.002\), five layouts retain a positive cost-saving certificate and the mean lower bound is 0.00253 (Table~\ref{tab:noise}). The prespecified error grid includes 0, 0.0001, 0.00025, 0.0005, 0.001, 0.002, 0.005 and 0.01. The last two cases give intervals that include zero. These synthetic channel calculations use the original codebooks. The simulation preserves the full sequence law by requiring the stated conditionally memoryless channel. A shared flip across two answers can preserve their parity exactly even when each answer has a positive marginal error probability.

\begin{table}[htbp]
\centering
\caption{Per-layout cost certificates at 0.20\% independent symmetric flips, with three-decimal prior releases and target AUC 0.80. The preordered floor is the exact-reply logical-skip lower bound divided by 0.996. The adaptive upper bound is the maximum prior-box cost of a feasible noisy mixture. All costs and saving lower bounds are rounded conservatively.}
\label{tab:noise}
\small
\begin{tabular}{@{}rrrr@{}}
\toprule
Layout & Preordered lower & Adaptive upper & Saving lower \\
\midrule
2 & 2.81015 & 2.81016 & 0.00000 \\
3 & 2.78836 & 2.79214 & 0.00000 \\
4 & 2.93094 & 2.91874 & 0.01221 \\
5 & 2.86383 & 2.85806 & 0.00578 \\
6 & 2.80853 & 2.81482 & 0.00000 \\
7 & 2.80923 & 2.80898 & 0.00025 \\
8 & 2.78878 & 2.78062 & 0.00816 \\
9 & 2.83765 & 2.83625 & 0.00141 \\
10 & 2.71905 & 2.73372 & 0.00000 \\
11 & 2.80695 & 2.81238 & 0.00000 \\
12 & 2.82379 & 2.84150 & 0.00000 \\
\bottomrule

\end{tabular}
\end{table}

\subsection*{Row--column spelling as an equal-cost boundary}

A standard six-by-six row--column stimulus condition has one positive row and one positive column, among 12 binary events. Let \(p_{ij}\) be an arbitrary known prior over target cells and \(m_q\) its 12 row and column marginals. The best terminal expected AUC is \(H=1/2+\sum_{q<q'}|m_q-m_{q'}|/40\), since each target always has two positive and ten negative events. Once a row or column is known, its paired ordering is determined and only the other group may have unresolved labels. With \(k\le 6\) probabilities in that group, the immediate benefit from verifying candidate \(i\) is \(\sum_{j\ne i}\min(p_i,p_j)/20\). The maximum is \((k-1)/(20k)\le 1/24\). With a higher support price the optimal policy stops after the first group becomes known. Until that time its only continuing history consists of negative answers, so its query order can be fixed in advance.

We certify that the largest single-query gain is at least \(69565217/1600000000\) whenever \(H\le4/5\). Within a weak order of the 12 marginals, both the initial score and the posterior score after one answer have linear representations with epigraph variables. There are \(\binom{11}{5}=462\) weak-order representative interleavings after permuting row and column labels and swapping the two groups. The repository generates rational lower bounds from the linear program duals. A separate integer implementation verifies the constraints and residual adjustments. The constant is above \(3/70\), and \(3/70>1/24\). At this price the optimal policy with remaining budget continues if the terminal AUC is below the target. A positive reply reveals one group. After six negative replies the six known negative types can be ranked correctly against all positives, giving at least \(4/5\). With a cap of at least six, the shared adaptive and preordered support functions at prices at least \(3/70\) therefore identify the same cost at AUC \(4/5\). This statement concerns the expected cost under a fixed known prior. It provides a structural comparison to the cross-stimulus masks.

\section*{Sources and analysis allocation}

The artifact gives the complete source and role records, including all candidate qualification and exploratory reports preserved in the project ledger. The manuscript's tabular validation grid was fixed before its test scores were calculated. The 2015 personalized comparison fixed subjects 2--12 and runs 1 and 2 as evaluation, with run 0 as the only per-subject calibration run. The test commit is \texttt{ae48e05891b10d6469404d98cc0bfac104b2887a}. The 2021 analysis pinned \texttt{2c18fda8c4683bece8da2fb340a39a416da0a44b}, used earlier development events from subject 1 and evaluated only subject 2's five declared offline runs. The stimulus codebooks and observed bits serve different roles. Public identifiers and links are in the main manuscript references and the artifact manifest. No new human data were collected for these analyses.

\subsection*{ICAR16 source, cost certificates and held-out reconstruction}

The source contains 1,525 rows and 16 binary item scores from the Synthetic Aperture Personality Assessment project. The 1,248 complete cases define the replay population. The query list in published item notation is \texttt{reason.4}, \texttt{reason.16}, \texttt{letter.7}, \texttt{letter.33}, \texttt{rotate.3} and \texttt{rotate.4}. The remaining ten observed responses give evaluation labels. Each scored response permits one query position in the form model. Both arms use the same three-reply cap, eligibility, cost per answered item and pretrial randomization. The data identify one observed response per item. Replay treats those responses as invariant to hypothetical changes of order or preceding items.

For any fixed scoring rule over the 20 potential outcome events, let \(r_i\) be the rank of event \(i\), with the top event assigned rank 19 and average ranks for ties. The number of concordant positive--negative pairs, with half credit for a tie, is \(\sum_i r_i Y_i-45\), since each examinee has ten positive events and there are 45 positive--positive pairs. Dividing by 100 yields the within-examinee AUC. Expected utility therefore depends on conditional correctness means and is linear in each such mean at every leaf. We compute each mixture's worst AUC by taking the conditional interval endpoint dictated by these coefficients, and then by allocating residual profile mass to the lowest-value profiles. Allocation to the highest-cost profiles supplies its worst expected cost. The lower-bound search enumerates all 720 preordered forms with optional skips and all adaptive actions up to the cap. Support prices and all stated cost bounds are evaluated with rational arithmetic.

The role hash and primary protocol were archived before reading response values. The target was \(0.7369098689\) and the first rounded-release comparison was inconclusive at the 0.05 threshold. Calibration-only examination of the two frozen mixtures supplied admissible laws yielding a sharper interval \([0,0.02647]\). That supplement was archived before the first use of held-out outcomes. The refined calibration lower bound is \(20321337033/15257152000\) questions for each class, and the common upper bound is about 1.35839. At the fixed target the held-out empirical law gives the exact cost \(84126881027/71219200000\) for each class. The true held-out outcomes also give identical results for the two deployed mixtures, each averaging AUC 0.73617 and cost 1.36054. The paired-bootstrap 95\% interval for cost is 1.33777 to 1.38331. The target-based oracle uses the evaluation law solely for the class-gap diagnostic. The frozen-mixture comparison uses the archived calibration policies throughout.

\section*{Relationship to the previous manuscript}

Version V749 contains the antecedent moment and orientation framework, fixed-score Census comparisons, uncertainty-weighted ranking, and comparisons on other datasets. The new Census pilot is a development reanalysis of that same source and evaluation split. It selects and weights terms using a rounded release and adds shared integer marginal propagation. The present version also reports the independent tabular validation, single-position query results, exact robust costs below the AUC ceiling, a two-scenario calibration certificate, and validation on independent examinees and stimulus trials. The related manuscript has its own archived PDF and reproduction package.


\begingroup
\small
\begin{thebibliography}{99}

\bibitem{prior}
Li, P. \emph{Budgeted AUC Ranking from Rounded Calibration Summaries}. Version V749 (2026). Related manuscript archived for review.

\bibitem{javdani}
Javdani, S. et al. Near optimal Bayesian active learning for decision making. \emph{Proc. 17th Int. Conf. Artificial Intelligence and Statistics} \textbf{33}, 430--438 (2014). \url{https://proceedings.mlr.press/v33/javdani14.html}

\bibitem{esfandiari}
Esfandiari, H., Karbasi, A. \& Mirrokni, V. Adaptivity in adaptive submodularity. \emph{Proc. 34th Conf. Learning Theory} \textbf{134}, 1823--1846 (2021). \url{https://proceedings.mlr.press/v134/esfandiari21a.html}

\bibitem{hellerstein}
Hellerstein, L., Kletenik, D., Liu, N. \& Witter, R. T. Adaptivity gaps for the stochastic Boolean function evaluation problem. \emph{arXiv} 2208.03810 (2022). \url{https://arxiv.org/abs/2208.03810}

\bibitem{greiner}
Greiner, R., Hayward, R. \& Molloy, M. Optimal depth-first strategies for And-Or trees. \emph{Proc. 18th Natl. Conf. Artificial Intelligence} (2002). \url{https://cdn.aaai.org/AAAI/2002/AAAI02-109.pdf}

\bibitem{bryant}
Bryant, R. E. Graph-based algorithms for Boolean function manipulation. \emph{IEEE Trans. Comput.} \textbf{C-35}, 677--691 (1986). \url{https://doi.org/10.1109/TC.1986.1676819}

\bibitem{condon}
Condon, D. M. \& Revelle, W. The International Cognitive Ability Resource: development and initial validation of a public-domain measure. \emph{Intelligence} \textbf{43}, 52--64 (2014). \url{https://doi.org/10.1016/j.intell.2014.01.004}

\bibitem{psychtools}
Revelle, W. \texttt{psychTools}: tools to accompany the \texttt{psych} package and related data. Version 2.6.4. \emph{CRAN} (2026). \url{https://search.r-project.org/CRAN/refmans/psychTools/html/ability.html}

\bibitem{thielen15}
Thielen, J., van den Broek, P., Farquhar, J. \& Desain, P. Broad-band visually evoked potentials: re(con)volution in brain-computer interfacing. \emph{PLoS ONE} \textbf{10}, e0133797 (2015). \url{https://doi.org/10.1371/journal.pone.0133797}

\bibitem{thielen21}
Thielen, J., Marsman, P., Farquhar, J. \& Desain, P. From full calibration to zero training for a code-modulated visual evoked potentials for brain--computer interface. \emph{J. Neural Eng.} \textbf{18}, 056007 (2021). \url{https://doi.org/10.1088/1741-2552/abecef}

\bibitem{census}
Census-Income (KDD). \emph{UCI Machine Learning Repository} (2000). \url{https://doi.org/10.24432/C5N30T}

\bibitem{shop}
Sakar, C. \& Kastro, Y. Online Shoppers Purchasing Intention Dataset. \emph{UCI Machine Learning Repository} (2018). \url{https://doi.org/10.24432/C5F88Q}

\bibitem{bean}
Koklu, M. \& Ozkan, I. Dry Bean. \emph{UCI Machine Learning Repository} (2020). \url{https://doi.org/10.24432/C50S4B}

\bibitem{donders15}
Thielen, J., Farquhar, J. \& Desain, P. Broad-band visually evoked potentials: re(con)volution in brain-computer interfacing. Version 3. \emph{Radboud Data Repository} (2024). \url{https://doi.org/10.34973/1ecz-1232}

\bibitem{donders21}
Thielen, J., Marsman, P., Farquhar, J. \& Desain, P. From full calibration to zero training for a code-modulated visual evoked potentials brain computer interface. Version 3. \emph{Radboud Data Repository} (2023). \url{https://doi.org/10.34973/9txv-z787}

\bibitem{nemar15}
c-VEP dataset from Thielen et al. (2015). \emph{NEMAR} nm000196, source commit \texttt{ae48e05}. \url{https://doi.org/10.82901/nemar.nm000196}

\bibitem{nemar21}
c-VEP dataset from Thielen et al. (2021). \emph{NEMAR} nm000214, source commit \texttt{2c18fda}. \url{https://doi.org/10.82901/nemar.nm000214}

\end{thebibliography}

\endgroup
\end{document}